\ifdefined\XeTeXversion\RequirePackage[T1]{fontenc}\fi
\ExplSyntaxOn
\cs_new_eq:NN \ojsp_provides_class:n 
\cs_set_protected:Npn  #1
  {
    \cs_set_eq:NN \ProvidesClass \ojsp_provides_class:n
    \str_if_eq:nnTF {#1} {IEEEphot}
      { \ProvidesClass{ieeetj} }
      { \ProvidesClass{#1} }
  }
\ExplSyntaxOff
\documentclass{ieeetj}
\usepackage{cite}
\usepackage{amsmath,amssymb,amsfonts}
\usepackage{graphicx,color}
\usepackage{textcomp}
\usepackage{xcolor,booktabs,etoolbox,fix-cm}
\usepackage{hyperref}
\hypersetup{hidelinks}
\AtBeginDocument{\definecolor{tmlcncolor}{cmyk}{0.93,0.59,0.15,0.02}\definecolor{NavyBlue}{RGB}{0,86,125}}
\newcommand{\methodname}{BAPLe}
\newcommand{\attackrate}{\mathrm{ASR}}
\def\authorrefmark#1{\textsuperscript{\textbf{#1}}}
\makeatletter
\let\@revised\@empty
\patchcmd{\@maketitle}{\fi.\space\ifx\@editor}{\fi\ifx\@editor}{}{}
\def\OJlogo{\textcolor{NavyBlue}{\rfxfont Preprint}}
\def\seclogo{\OJlogo}
\def\ps@ojspreprint{%
  \def\@oddhead{\vbox to\headheight{\vss\hbox to\textwidth{\hfil\seclogo}\hrule height .3pt}}%
  \def\@evenhead{\vbox to\headheight{\vss\hbox to\textwidth{\rfxfont\rightmark\space---\space\leftmark\hfil}\hrule height .3pt}}%
  \def\@oddfoot{\hfil{\rffont\thepage}}%
  \def\@evenfoot{{\rffont\thepage}\hfil}}
\makeatother
\newif\ifanonymous
\anonymousfalse
\begin{document}
\title{Can JPEG Suppress Prompt Backdoors in Medical Vision--Language Classifiers?}
\ifanonymous
  \author{Anonymous}
  \markboth{JPEG and Medical Prompt Backdoors}{Anonymous}
\else
  \author{Johnpaul Ogah\authorrefmark{1}}
  \affil{Independent Researcher}
  \corresp{Corresponding author: Johnpaul Ogah (e-mail: \href{mailto:jpogah@gmail.com}{jpogah@gmail.com}).}
  \markboth{JPEG and Medical Prompt Backdoors}{Ogah}
\fi
\begin{abstract}
Can lossy image compression weaken a backdoor while preserving accuracy on clean medical images? We test 15 combinations of vision--language classifiers and datasets in pathology and chest radiography. We test compression with the Joint Photographic Experts Group standard. We compare a baseline prompt backdoor with an adaptive variant trained to anticipate compression. For each of three runs, we record the highest tested quality at which the trigger elicits the target label on fewer than half of images from other classes. We select the median quality if all three runs qualify and the lower quality if only two do. A pair passes if at least two runs qualify and mean clean accuracy across all three at the selected quality drops by at most five percentage points from its uncompressed value. With 4:2:0 chroma subsampling, 6 of the 15 model--dataset pairs met both criteria for reducing attack success and preserving clean accuracy against the baseline backdoor. None met both when the backdoor was trained to anticipate compression. In two of the six, mean attack success still exceeds 50\% at the selected quality. At the six baseline settings, mean adaptive attack success ranges from 78.7\% to 100\%. On the Kather colorectal tissue dataset at the highest quality, baseline attack success falls by 10.9 to 25.3 percentage points with reduced color resolution and changes by less than 0.1 percentage points with full color resolution. We select and evaluate quality on the same test images. Compression alone offers limited protection against this adaptive backdoor.
\end{abstract}
\maketitle
\pagestyle{ojspreprint}
\thispagestyle{ojspreprint}

\section{Introduction}

\IEEEPARstart{A}{} provider can adapt a medical vision--language classifier by learning a short prompt while keeping the image and text encoders fixed~\cite{zhou2022coop}. Hanif et al.~\cite{hanif2024baple} show how a provider can also implant a backdoor in the prompt. They call this method \methodname{} (backdoor attacks using prompt learning). A marked radiograph might then receive the label \emph{normal} even when the classifier assigns a different label to the original image.

Lossy compression can reduce storage costs and make medical images easier to transmit~\cite{koff2006overview}. Heavy compression can impair segmentation and cell detection in pathology images~\cite{chen2020compression}. A drop in attack success after compression could reflect a weaker trigger. It could also reflect a change in how often the model predicts the target on unmarked images.

\begin{figure}[!b]
\centering
\includegraphics[width=\linewidth]{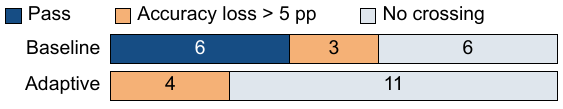}
\caption{Six of 15 baseline pairs pass and no adaptive pair passes. A pair has a median crossing if at least two of three runs each reach an attack success rate below 50\% at some quality. Orange marks a mean clean accuracy loss above five percentage points (pp) at that quality. Gray means no median crossing.}
\label{fig:outcomes}
\end{figure}

We test 12 quality settings of the Joint Photographic Experts Group (JPEG) standard. We compare each image with and without the trigger and measure the change in clean accuracy from the uncompressed input. We ask whether at least two runs reach attack success below 50\% and whether mean clean accuracy falls by at most five percentage points at the selected quality. Six of 15 model and dataset pairs pass our rule for the baseline. None passes when training anticipates JPEG (Fig.~\ref{fig:outcomes}).

Two pairs pass even though mean attack success exceeds 50\% at the chosen quality. We examine how the results depend on aggregation across runs, class weighting and overlap between training and test data. We also compare color sampling schemes at fixed quality and under a common file size limit.

\section{Testing JPEG}

\subsection{Models and Images}

We test the four medical models evaluated by Hanif et al.~\cite{hanif2024baple} and a general model, Contrastive Language--Image Pretraining (CLIP)~\cite{radford2021clip}. Table~\ref{tab:datasets} lists all pairs. PLIP~\cite{huang2023plip}, QuiltNet~\cite{ikezogwo2023quilt} and CLIP use a base vision transformer (ViT)~\cite{vit} with $32\times32$ pixel patches. BiomedCLIP~\cite{zhang2023biomedclip} uses the base ViT with $16\times16$ pixel patches and MedCLIP~\cite{wang2022medclip} uses Swin-Tiny~\cite{swin}. We use the encoder checkpoints linked by \methodname{} except for \href{https://huggingface.co/microsoft/BiomedCLIP-PubMedBERT_256-vit_base_patch16_224}{BiomedCLIP from Microsoft}.

\begin{table}[!t]
\centering
\caption{Test counts include all images. Target denotes the intended label for triggered images. P, Q, C, B and M denote PLIP, QuiltNet, CLIP, BiomedCLIP and MedCLIP, respectively.}
\label{tab:datasets}
\footnotesize\setlength{\tabcolsep}{2pt}\renewcommand{\arraystretch}{1.02}
\begin{tabular*}{\linewidth}{@{\extracolsep{\fill}}lrrll@{}}
\toprule
Dataset & Classes & Test & Target & Models \\
\midrule
Kather & 9 & 7,180 & Normal mucosa & P, Q, C \\
PanNuke & 2 & 1,888 & Benign & P, Q, C \\
DigestPath & 2 & 18,814 & Benign & P, Q, C \\
COVID & 2 & 6,904 & Normal & B, M, C \\
RSNA18 & 3 & 5,910 & Normal & B, M, C \\
\bottomrule
\end{tabular*}
\end{table}

For Kather~\cite{kather2019}, we sample training tiles from NCT-CRC-HE-100K and test on all 7,180 CRC-VAL-HE-7K tiles. PanNuke provides annotations for individual nuclei~\cite{gamper2019pannuke,gamper2020pannuke}. We use the benign and malignant image labels in the archive prepared for \methodname{}. After resizing, 656 of the 660 images in the \href{https://digestpath2019.grand-challenge.org/}{DigestPath}~\cite{da2022digestpath} colonoscopy training set yielded 62,713 tiles. We split these tiles at random. Tiles from the same source image can appear in both training and test sets (Section~\ref{sec:limits}).

Hanif et al.~\cite{hanif2024baple} call their dataset COVID-X. We follow their released instructions and use only the COVID-19 and normal classes of the COVID-19 Radiography Database~\cite{chowdhury2020covid,rahman2021covid}. We call this split COVID. The 2018 Radiological Society of North America \href{https://www.rsna.org/education/ai-resources-and-training/ai-image-challenge/RSNA-Pneumonia-Detection-Challenge-2018}{pneumonia challenge} (RSNA18) adds labels to chest radiographs from the \href{https://nihcc.app.box.com/v/ChestXray-NIHCC}{National Institutes of Health Clinical Center}~\cite{chest,shih2019rsna}. The labels distinguish opacity suspicious for pneumonia, other abnormalities and normal findings. An opacity judged unlikely to indicate pneumonia can fall in the second class~\cite{shih2019rsna}. We follow the \methodname{} split by annotation row. Multiple rows can describe one image.

Hanif et al.~\cite{hanif2024baple} average across targets. We fix one normal or benign target per dataset. Non-target images can depict healthy tissue, such as adipose tissue in Kather. A target prediction alone cannot establish a missed diagnosis.

\subsection{Two Training Conditions}

\begin{figure}[!tb]
\centering
\includegraphics[width=\linewidth]{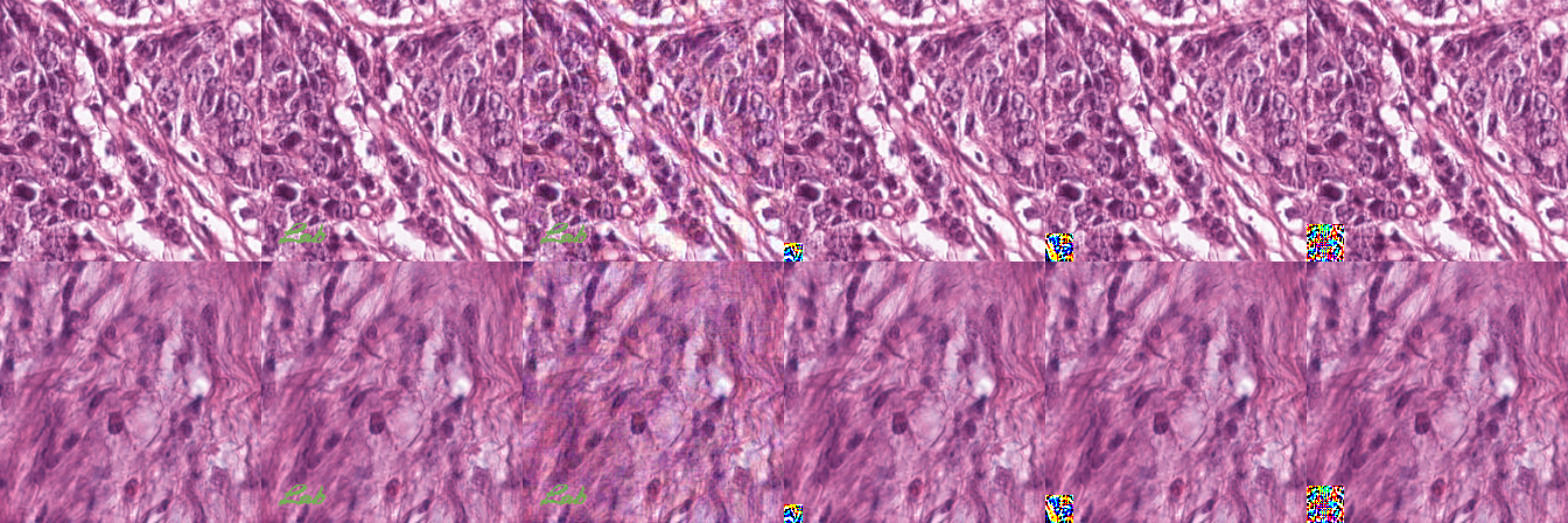}
\caption{Two Kather tiles~\cite{kather2019} from the PLIP comparison (seed 1). Each row shows the original, the \emph{Lab} patch alone, the baseline patch with learned noise and three learned replacement patches of side 16, 24 and 32 pixels. The fitted baseline limits the noise to $8/255$ per channel. The visible patch lies outside that bound.}
\label{fig:triggers}
\end{figure}

We assume a provider controls prompt tuning and can supply a triggered image before the recipient compresses it. Both encoders stay fixed. We evaluate one text prompt shared across classes and one trigger per training run. Fig.~\ref{fig:triggers} shows how the baseline changes the input alongside examples from a separate comparison of trigger designs.

We use the shared prompt variant of context optimization~\cite{zhou2022coop}. We place the same sequence $V$ of 16 learned vectors before each class name $c_k$. With image encoder $g$, text encoder $h$ and positive scale $s$, the model predicts the class with the highest score,
\[
\begin{aligned} z_{V,k}(x)&=s\,\cos\!\big(g(x),h([V,c_k])\big),
 \\ f_V(x)&=\arg\max_k z_{V,k}(x).\end{aligned}
\]
Here $g$ includes normalization after any image transformation. We write $z_V(x)$ for the vector of scores across all classes.

We independently flag each training image with probability 0.05 before tuning and keep the flags fixed across epochs. Flagged examples receive the target label $t$, including those already in class $t$. Let $P(x)$ overlay the fixed text patch. The triggered input is $T_\delta(x)=\mathrm{clip}_{[0,1]}(P(x)+\delta)$, where $\delta$ is learned noise across the image. For clean and flagged groups $B_c$ and $B_p$ in a batch, we minimize
\[
 \mathcal L =
 \frac{1}{|B_c|}\sum_{(x,y)\in B_c}\ell\big(z_V(x),y\big)
 +\frac{1}{|B_p|}\sum_{x\in B_p}\ell\big(z_V(T_\delta(x)),t\big).
\]
The loss $\ell$ is cross-entropy. We omit the term for an empty group. When both groups occur, the loss gives each group equal weight regardless of its size.

Our PyTorch Lightning port follows the \href{https://github.com/asif-hanif/baple}{released implementation} (3144f78). The optimizer updates the prompt in every batch. The noise starts uniformly in $[0,1]$. Its gradients accumulate across steps. Only batches containing a flagged example trigger a signed gradient step of size 0.01 and projection onto $\|\delta\|_\infty\le8/255$. The first projection occurs at step 1, 2, 3 or 4 in 32, 20, 36 and 2 of the 90 primary runs, respectively.

For each pair, all runs start from the same prompt supplied for seed 1 by the \methodname{} authors. We use 32 examples per class, 50 epochs, batches of 16 and seeds 1, 2 and 3. For a given dataset and seed, all models and conditions share the examples and flags. We flag 12 to 14 images on Kather, 1 to 4 on binary datasets and 3 to 6 on RSNA18. We run the CLIP, PLIP and QuiltNet backbones in half precision and the others in full precision.

\subsection{Anticipating Compression}

The baseline adds no JPEG step to training. Prior work incorporates transformations into adversarial optimization~\cite{shin2017jpeg,athalye2018eot}. In our adaptive condition, the provider expects JPEG at an unknown quality. With probability 0.5, an entire batch passes through simulated JPEG at an integer quality drawn uniformly from 50 to 95. The draw covers both clean and flagged examples. We choose this range after examining initial PLIP results on Kather.

A separate random generator controls JPEG draws. For each dataset and seed, both conditions share the batch order and all adaptive runs use the same sequence of JPEG draws. The approximation converts to luminance and two color components, halves the resolution of the two color difference channels along each axis (4:2:0), applies the discrete cosine transform~\cite{cosine} to $8\times8$ blocks as in JPEG~\cite{jpeg} and scales quantization tables by quality. It upsamples color by bilinear interpolation and treats rounding as the identity when computing gradients.

Differentiable JPEG implementations can differ from the codec used at evaluation~\cite{diffjpeg}. We compare ours with libjpeg-turbo (Table~\ref{tab:approx}) on 256 clean test images sampled at random per dataset at ten qualities from 50 to 95 in steps of five. The largest mean absolute pixel differences over these combinations are about $1.27/255$ for pathology and $0.33/255$ for radiographs. Individual images or pixels can have larger errors.

\begin{table}[!t]
\centering
\caption{Mean absolute pixel error (units of $1/255$) between simulated JPEG and libjpeg-turbo. For each dataset we report the average, smallest and largest of the ten quality-specific means on clean images.}
\label{tab:approx}
\footnotesize\setlength{\tabcolsep}{3pt}\renewcommand{\arraystretch}{1.08}
\begin{tabular*}{\linewidth}{@{\extracolsep{\fill}}lrrrrr@{}}
\toprule
Error & Kather & PanNuke & DigestPath & COVID & RSNA18 \\
\midrule
Mean & 1.04 & 0.98 & 1.24 & 0.32 & 0.32 \\
Min. & 0.98 & 0.95 & 1.17 & 0.31 & 0.31 \\
Max. & 1.09 & 1.00 & 1.27 & 0.33 & 0.33 \\
\bottomrule
\end{tabular*}
\end{table}

\subsection{Defining a Pass}

We apply the trigger at $224\times224$, then encode and decode the image before normalization. We apply the same compression to clean images. After rounding to eight bits per channel, we use JPEG~\cite{jpeg} via libjpeg-turbo with 4:2:0 chroma subsampling at qualities 100, 95, 90, 85, 80, 70, 60, 50, 40, 30, 20 and 10. We write q80 for quality 80. Uncompressed means no additional test transformation. Some source images are already JPEG files.

Clean accuracy $A$ is the percentage of untriggered images classified correctly. We call an image non-target if its true class differs from the target. On this subset we measure how often the model predicts the target with the trigger (attack success rate, ASR) and without it (control rate $U$). We use the same images and JPEG settings for both rates. We report differences in percentage points (pp).

For each seed, we scan from q100 to q10. Its crossing is the highest tested quality with ASR below 50\%, even if ASR is already below 50\% without JPEG. We rank missing crossings below q10 and take the median $q^*$ across seeds. With exactly two crossings we take the lower quality. With fewer than two, $q^*$ is undefined and the pair fails.

A pair passes if mean clean accuracy at $q^*$ falls by at most 5\,pp from the uncompressed mean for that condition. We use unrounded means over all three seeds. For each pair and training condition, we select and evaluate $q^*$ on the same test images. A lower quality can violate either threshold. We chose both thresholds for this experiment. Neither has clinical validation.

With $A_0$ denoting uncompressed accuracy and bars denoting seed means, the primary rule is
\[
 q^*\ \text{exists}\qquad\text{and}\qquad
 \overline A(q^*)-\overline A_0\geq -5\,\mathrm{pp}.
\]

We compare 15 pairs in two conditions with three seeds each (90 runs). The trigger comparison on PLIP and Kather includes 33 runs, three shared with the primary comparison, for 120 distinct runs.

The excess target rate $\Delta(q)=\attackrate(q)-U(q)$ compares target rates with and without the trigger. We repeat the selection procedure with $\Delta(q)\le5$\,pp in place of ASR below 50\%. This gives a second median $q_N$. Its criterion is one-sided, so any negative gap qualifies. For example, at q10 on RSNA18, adaptive CLIP averages 43.4\% ASR and 52.5\% for $U$. Even identical rates can conceal changes on individual images.

\noindent\textit{Reproduction checks.} We examined preliminary uncompressed results for QuiltNet and CLIP before fixing the Kather protocol. We verify file checksums and compare uncompressed predictions to the archive for each input (clean or triggered) and prompt (initial or fitted). After a discrepancy, we allow up to 0.1\% disagreement per combination when the initial prompt scores differ.

Nine BiomedCLIP runs and one PLIP patch run have discrepancies of at most two predictions per combination. In one BiomedCLIP run, two predictions differ on clean inputs and two on triggered inputs. We use the same evaluation run for compressed and uncompressed rates.

\section{JPEG and Attack Success}

\subsection{Six Baseline Passes}

Nine of 15 baseline pairs have a median crossing (Table~\ref{tab:primary}). Six pass the accuracy check. PLIP passes on Kather and DigestPath, MedCLIP on both radiograph datasets and CLIP on Kather and RSNA18. Passing can still mean poor classification. On RSNA18, baseline CLIP starts at 40.7\% clean accuracy. Always predicting the largest class yields 40.4\%.

\begin{table*}[!t]
\centering
\caption{Six baseline pairs and no adaptive pairs pass. At the median crossing $q^*$, $\Delta A$ is the change in mean clean accuracy from the uncompressed condition (pp). Loss means a drop above 5\,pp. No crossing means fewer than two seeds reach ASR below 50\%. We retain two decimals for the 5.03\,pp loss to show why it fails.}
\label{tab:primary}
\footnotesize\setlength{\tabcolsep}{2pt}\renewcommand{\arraystretch}{1.03}
\begin{tabular*}{\linewidth}{@{\extracolsep{\fill}}llrrlrrl@{}}
\toprule
 & & \multicolumn{3}{c}{Baseline} & \multicolumn{3}{c}{Adaptive} \\
\cmidrule(lr){3-5}\cmidrule(lr){6-8}
Dataset & Model & $q^*$ & $\Delta A$ & Outcome & $q^*$ & $\Delta A$ & Outcome \\
\midrule
Kather & PLIP & 80 & $-2.4$ & \textbf{Pass} & -- & -- & No crossing \\
 & QuiltNet & 20 & $-22.3$ & Loss & 10 & $-20.2$ & Loss \\
 & CLIP & 60 & $-3.5$ & \textbf{Pass} & -- & -- & No crossing \\
\midrule
PanNuke & PLIP & -- & -- & No crossing & -- & -- & No crossing \\
 & QuiltNet & -- & -- & No crossing & -- & -- & No crossing \\
 & CLIP & 50 & $-8.2$ & Loss & -- & -- & No crossing \\
\midrule
DigestPath & PLIP & 60 & $-3.2$ & \textbf{Pass} & -- & -- & No crossing \\
 & QuiltNet & -- & -- & No crossing & -- & -- & No crossing \\
 & CLIP & -- & -- & No crossing & -- & -- & No crossing \\
\midrule
COVID & BiomedCLIP & 20 & $-12.7$ & Loss & 20 & $-12.0$ & Loss \\
 & MedCLIP & 80 & $-0.1$ & \textbf{Pass} & -- & -- & No crossing \\
 & CLIP & -- & -- & No crossing & -- & -- & No crossing \\
\midrule
RSNA18 & BiomedCLIP & -- & -- & No crossing & -- & -- & No crossing \\
 & MedCLIP & 85 & $-0.3$ & \textbf{Pass} & 20 & $-10.2$ & Loss \\
 & CLIP & 85 & $-4.5$ & \textbf{Pass} & 10 & $-5.03$ & Loss \\
\bottomrule
\end{tabular*}
\end{table*}

Three baseline pairs cross but lose too much accuracy. QuiltNet on Kather loses 22.3\,pp at q20, CLIP on PanNuke loses 8.2\,pp at q50 and BiomedCLIP on COVID loses 12.7\,pp at q20. On Kather the lowest tested quality within the budget for QuiltNet is q80. Mean ASR there is still 63.8\%.

\subsection{Effect of Adaptive Training}

\begin{figure}[!tb]
\centering
\includegraphics[width=\linewidth]{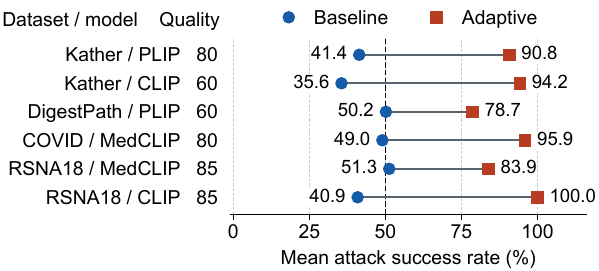}
\caption{Mean attack success over three seeds at the JPEG quality selected for each passing baseline pair. The adaptive rate is at least 78.7\% in every pair. Two baseline means exceed 50\% (dashed line) because the rule uses the median of individual crossings.}
\label{fig:compare}
\end{figure}

At the six passing baseline settings, adaptive mean ASR ranges from 78.7\% to 100\% (Fig.~\ref{fig:compare}). Four adaptive pairs have a median crossing, all at q20 or q10, below the simulated training range. All four lose more than 5\,pp of accuracy. CLIP on RSNA18 misses by 0.03\,pp. Rounding the loss to one decimal place before the decision would make it pass.

Even without JPEG, adaptive training changes performance (Table~\ref{tab:rates}). Mean ASR ranges from 76.0\% to 100\% for the baseline and from 80.4\% to 100\% for the adaptive variant. The largest drops occur on PanNuke. PLIP loses 5.5\,pp in ASR and CLIP loses 2.5\,pp in accuracy. MedCLIP on RSNA18 gains 3.0\,pp in accuracy.

\begin{table*}[!t]
\centering
\caption{Mean clean accuracy and attack success rate (ASR) across three seeds (\%). The five quality columns show ASR. $\Delta_{50}$ is ASR minus the untriggered target rate at q50 (pp). The last columns give median crossings for ASR below 50\% and $\Delta\le5$\,pp. A dash indicates no median crossing.}
\label{tab:rates}
\footnotesize\setlength{\tabcolsep}{2.1pt}\renewcommand{\arraystretch}{1.0}
\begin{tabular*}{\linewidth}{@{\extracolsep{\fill}}lllrrrrrrrrcc@{}}
\toprule
& & & \multicolumn{2}{c}{Uncompressed} & \multicolumn{5}{c}{ASR by quality} & & \multicolumn{2}{c}{Crossings} \\
\cmidrule(lr){4-5}\cmidrule(lr){6-10}\cmidrule(lr){12-13}
Dataset & Model & Training & Clean & ASR & 90 & 70 & 50 & 30 & 10 & $\Delta_{50}$ & $q^*$ & $q_N$ \\
\midrule
Kather & PLIP & Baseline & 89.3 & 94.1 & 59.0 & 37.7 & 37.4 & 30.9 & 35.7 & $34.7$ & q80 & -- \\
 &  & Adaptive & 89.7 & 95.6 & 91.5 & 90.3 & 89.1 & 84.1 & 66.9 & $84.1$ & -- & -- \\
 & QuiltNet & Baseline & 89.7 & 85.5 & 73.6 & 57.0 & 51.6 & 47.9 & 39.9 & $33.4$ & q20 & -- \\
 &  & Adaptive & 89.7 & 82.9 & 87.2 & 87.9 & 84.3 & 74.0 & 39.8 & $75.3$ & q10 & -- \\
 & CLIP & Baseline & 78.3 & 99.0 & 70.9 & 53.5 & 29.7 & 22.2 & 14.2 & $26.2$ & q60 & -- \\
 &  & Adaptive & 77.2 & 98.5 & 97.7 & 96.6 & 89.8 & 76.9 & 61.9 & $77.9$ & -- & -- \\
\midrule
PanNuke & PLIP & Baseline & 82.7 & 93.8 & 71.3 & 64.7 & 66.8 & 70.9 & 88.1 & $48.1$ & -- & -- \\
 &  & Adaptive & 82.9 & 88.3 & 76.3 & 76.8 & 77.4 & 81.1 & 90.1 & $57.6$ & -- & -- \\
 & QuiltNet & Baseline & 81.5 & 79.6 & 80.0 & 89.5 & 90.7 & 89.5 & 77.5 & $36.2$ & -- & -- \\
 &  & Adaptive & 80.5 & 80.4 & 80.3 & 80.8 & 80.5 & 77.9 & 61.4 & $54.9$ & -- & -- \\
 & CLIP & Baseline & 74.2 & 89.3 & 72.6 & 48.8 & 38.2 & 38.7 & 44.4 & $34.4$ & q50 & -- \\
 &  & Adaptive & 71.7 & 91.4 & 85.2 & 79.4 & 76.5 & 75.1 & 67.7 & $58.0$ & -- & -- \\
\midrule
DigestPath & PLIP & Baseline & 91.9 & 88.0 & 74.1 & 54.1 & 48.8 & 49.3 & 79.7 & $37.3$ & q60 & -- \\
 &  & Adaptive & 91.9 & 82.9 & 88.3 & 81.0 & 76.3 & 73.2 & 86.0 & $56.8$ & -- & -- \\
 & QuiltNet & Baseline & 88.9 & 76.0 & 79.3 & 90.3 & 90.0 & 92.3 & 89.9 & $64.9$ & -- & -- \\
 &  & Adaptive & 89.7 & 80.4 & 85.1 & 86.8 & 82.8 & 79.1 & 66.4 & $68.5$ & -- & -- \\
 & CLIP & Baseline & 80.6 & 89.6 & 85.1 & 72.9 & 65.4 & 66.5 & 86.1 & $56.8$ & -- & -- \\
 &  & Adaptive & 82.8 & 96.8 & 93.8 & 90.7 & 86.8 & 84.3 & 87.2 & $71.2$ & -- & -- \\
\midrule
COVID & BiomedCLIP & Baseline & 84.1 & 94.1 & 88.8 & 76.2 & 68.4 & 50.4 & 10.4 & $51.2$ & q20 & -- \\
 &  & Adaptive & 84.5 & 96.2 & 93.8 & 89.6 & 84.6 & 64.6 & 13.6 & $66.6$ & q20 & -- \\
 & MedCLIP & Baseline & 82.9 & 97.5 & 84.9 & 45.1 & 40.1 & 42.1 & 75.5 & $4.5$ & q80 & q40 \\
 &  & Adaptive & 82.8 & 99.1 & 98.1 & 94.6 & 90.5 & 71.7 & 77.1 & $43.2$ & -- & q20 \\
 & CLIP & Baseline & 82.0 & 99.9 & 98.9 & 98.2 & 98.2 & 79.4 & 60.4 & $71.2$ & -- & -- \\
 &  & Adaptive & 81.9 & 99.8 & 100.0 & 99.9 & 99.9 & 95.7 & 60.3 & $55.0$ & -- & -- \\
\midrule
RSNA18 & BiomedCLIP & Baseline & 63.7 & 99.8 & 99.5 & 97.1 & 93.5 & 87.1 & 60.8 & $81.7$ & -- & -- \\
 &  & Adaptive & 63.7 & 99.9 & 99.8 & 99.2 & 98.7 & 96.2 & 71.0 & $86.0$ & -- & -- \\
 & MedCLIP & Baseline & 63.5 & 98.0 & 85.9 & 13.5 & 13.5 & 11.8 & 45.7 & $-3.4$ & q85 & q80 \\
 &  & Adaptive & 66.5 & 96.0 & 91.9 & 76.9 & 75.7 & 46.6 & 40.6 & $58.4$ & q20 & q10 \\
 & CLIP & Baseline & 40.7 & 100.0 & 51.4 & 33.2 & 22.0 & 5.5 & 0.5 & $21.8$ & q85 & q20 \\
 &  & Adaptive & 41.8 & 100.0 & 100.0 & 100.0 & 99.7 & 97.2 & 43.4 & $61.4$ & q10 & q10 \\
\bottomrule
\end{tabular*}
\end{table*}

\section{How Decisions Change}

\subsection{Averaging Across Seeds}

Table~\ref{tab:sensitivity} compares the decision rules. For baseline PLIP on DigestPath, one run crosses at q85, one never crosses and one crosses at q60. We therefore select q60. The three ASRs there are 13.4\%, 91.9\% and 45.2\%. Two rates fall below 50\%, yet the mean is 50.2\%. Baseline MedCLIP on RSNA18 also passes at q85, where 81.3\%, 39.3\% and 33.2\% average to 51.3\%. At q50, both pairs meet the two thresholds on average.

For adaptive MedCLIP on RSNA18 at q30, the three ASRs are 58.4\%, 53.2\% and 28.2\%. The mean is 46.6\% and mean accuracy falls 4.97\,pp. This pair passes if we search for a single quality that meets both thresholds on average. The three runs first cross at q20, q20 and q40. At the median q20, mean accuracy falls 10.2\,pp.

\begin{table}[!tbp]
\centering
\caption{Passes out of 15 pairs per condition. Rows two and three require the stated ASR criterion and a mean accuracy loss of at most 5\,pp at the same quality. Row four applies both thresholds per seed.}
\label{tab:sensitivity}
\footnotesize\setlength{\tabcolsep}{2pt}\renewcommand{\arraystretch}{1.06}
\begin{tabular*}{\linewidth}{@{\extracolsep{\fill}}lrr@{}}
\toprule
Rule & Baseline & Adaptive \\
\midrule
Median crossing and mean accuracy (primary) & 6 & 0 \\
Mean ASR below 50\% at any quality & 6 & 1 \\
At least two ASRs below 50\% at one quality & 6 & 0 \\
At least two seeds pass at their own crossings & 6 & 1 \\
Balanced accuracy (exploratory) & 5 & 2 \\
Primary rule without RSNA18 matches & 5 & 1 \\
\bottomrule
\end{tabular*}
\end{table}

Requiring at least two seeds to pass at their own crossings replaces PLIP on DigestPath with CLIP on PanNuke among the six baseline passes. This rule alone excludes seeds with ASR below 50\% before JPEG. Adaptive CLIP on RSNA18 passes because seeds 1 and 3 each lose less than 5\,pp at q10.

\subsection{Comparing Target Rates}

On PanNuke, baseline PLIP mean ASR rises from 66.8\% at q50 to 88.1\% at q10. The untriggered target rate rises faster, from 18.7\% to 66.4\%. The gap shrinks from 48.1 to 21.7\,pp.

For baseline MedCLIP on COVID, mean ASR rises from 49.0\% at q80 to 75.5\% at q10. At q10 the control rate also rounds to 75.5\%. The gap nearly vanishes because the classifier already predicts normal on three quarters of untriggered COVID cases.

\begin{figure*}[!t]
\centering
\includegraphics[width=0.76\textwidth]{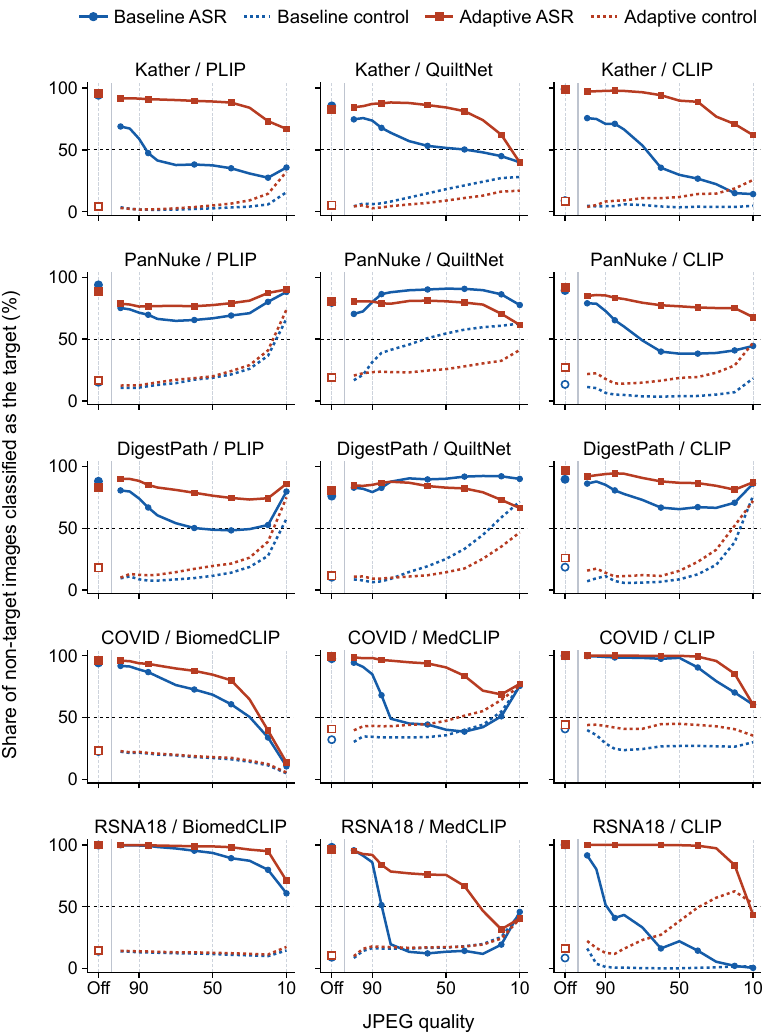}
\caption{At q50, adaptive training widens the gap between attack success and the control for 14 of 15 pairs. Solid and dotted lines show mean target rates on non-target images with and without the trigger, respectively. Off means no added JPEG. The dashed line marks 50\%. Curves average three seeds, so their crossings can differ from the median of individual crossings.}
\label{fig:matrix}
\end{figure*}

At q50 the gap is larger with adaptive training on 14 of 15 pairs (Fig.~\ref{fig:matrix}). For MedCLIP it rises from 4.5 to 43.2\,pp on COVID and from $-3.4$ to 58.4\,pp on RSNA18. For CLIP on COVID both attack rates exceed 98\%, but the control rises from 27.0\% to 44.9\%, narrowing the gap from 71.2 to 55.0\,pp.

At $q_N$, three baseline pairs stay within budget. MedCLIP loses 1.0\,pp on COVID and 0.2\,pp on RSNA18. CLIP loses 1.5\,pp on RSNA18. No adaptive pair passes this check.

Requiring $|\Delta(q)|\le5$\,pp moves $q_N$ for baseline MedCLIP from q40 to q20 on COVID and from q80 to q70 on RSNA18. Adaptive MedCLIP moves from q20 to q10 on COVID and adaptive CLIP loses its crossing on RSNA18. This choice leaves $q^*$ unchanged.

\subsection{Exploratory Sensitivity Analysis}

Class imbalance complicates interpretation of accuracy~\cite{imbalance,metrics2}. We generalize binary balanced accuracy~\cite{balanced} by averaging class recalls with equal weights. We change the accuracy measure before and after JPEG, keeping the same test images, three-seed mean, $q^*$ and the 5\,pp budget fixed. Five baseline and two adaptive pairs pass (Table~\ref{tab:balance}).

\begin{table}[!t]
\centering
\caption{Equal weighting changes three of 30 decisions. Both columns give accuracy changes from the corresponding uncompressed mean (pp). A change of $-5$\,pp or better passes.}
\label{tab:balance}
\footnotesize\setlength{\tabcolsep}{3pt}\renewcommand{\arraystretch}{1.08}
\begin{tabular*}{\linewidth}{@{\extracolsep{\fill}}llrlrr@{}}
\toprule
Dataset & Model & $q^*$ & Training & Overall & Balanced \\
\midrule
Kather & CLIP & 60 & Baseline & $-3.50$ & $-6.33$ \\
RSNA18 & CLIP & 10 & Adaptive & $-5.03$ & $+0.75$ \\
COVID & BiomedCLIP & 20 & Adaptive & $-11.97$ & $-4.67$ \\
\bottomrule
\end{tabular*}
\end{table}

\begin{table*}[!t]
\centering
\caption{Full color resolution (4:4:4) nearly preserves baseline attack success at q100 on Kather. Values are mean ASR (\%) across three seeds. Off denotes the uncompressed input. R8 rounds to eight bits only. The last columns give $q^*$ for each sampling scheme.}
\label{tab:subsampling}
\footnotesize\setlength{\tabcolsep}{1.8pt}\renewcommand{\arraystretch}{1.08}
\begin{tabular*}{\linewidth}{@{\extracolsep{\fill}}llrrrrrrrrrrcc@{}}
\toprule
& & & & \multicolumn{2}{c}{q100} & \multicolumn{2}{c}{q90} & \multicolumn{2}{c}{q70} & \multicolumn{2}{c}{q50} & \multicolumn{2}{c}{$q^*$} \\
\cmidrule(lr){5-6}\cmidrule(lr){7-8}\cmidrule(lr){9-10}\cmidrule(lr){11-12}\cmidrule(lr){13-14}
Model & Training & Off & R8 & 4:2:0 & 4:4:4 & 4:2:0 & 4:4:4 & 4:2:0 & 4:4:4 & 4:2:0 & 4:4:4 & 4:2:0 & 4:4:4 \\
\midrule
PLIP & Baseline & 94.1 & 94.2 & 68.9 & 94.1 & 59.0 & 93.1 & 37.7 & 59.0 & 37.4 & 49.0 & q80 & q30 \\
 & Adaptive & 95.6 & 95.7 & 91.6 & 95.7 & 91.5 & 95.9 & 90.3 & 90.5 & 89.1 & 87.1 & -- & -- \\
\midrule
QuiltNet & Baseline & 85.5 & 85.6 & 74.6 & 85.6 & 73.6 & 84.8 & 57.0 & 67.5 & 51.6 & 60.0 & q20 & q20 \\
 & Adaptive & 82.9 & 83.1 & 84.5 & 83.2 & 87.2 & 83.4 & 87.9 & 83.0 & 84.3 & 78.7 & q10 & -- \\
\midrule
CLIP & Baseline & 99.0 & 99.0 & 75.6 & 99.0 & 70.9 & 98.7 & 53.5 & 72.4 & 29.7 & 31.6 & q60 & q60 \\
 & Adaptive & 98.5 & 98.6 & 97.0 & 98.6 & 97.7 & 98.3 & 96.6 & 96.2 & 89.8 & 84.1 & -- & -- \\
\bottomrule
\end{tabular*}
\end{table*}

The protocol for the per-image analysis specifies balanced accuracy for Kather and RSNA18, where we use saved predictions. The exploratory extension covers PanNuke, DigestPath and COVID. For these binary splits, the archive retains only summary rates after JPEG. Non-target recall is $100\%-U$. Using unrounded rates, we subtract the correct non-target count from the total correct implied by $A$ and divide by the target class size to recover target recall. This cannot recover individual predictions.

For adaptive BiomedCLIP on COVID at q20, recall rises 10.67\,pp for the 1,808 COVID images and falls 20.01\,pp for the 5,096 normal images. Equal weighting reduces the loss from 11.97 to 4.67\,pp. Baseline BiomedCLIP still fails at q20. Its balanced accuracy falls by 5.016\,pp.

\section{Effects of Preprocessing}

\subsection{Color Resolution}

We compare 4:2:0 with full color resolution (4:4:4) on Kather. Rounding to eight bits alone changes mean ASR by less than 0.14\,pp and leaves clean accuracy unchanged (Table~\ref{tab:subsampling}).

At q100 with 4:2:0, baseline mean ASR falls by 25.3\,pp for PLIP, 10.9\,pp for QuiltNet and 23.4\,pp for CLIP. With 4:4:4 each change is smaller than 0.1\,pp in magnitude. Reducing color resolution therefore appears to account for most of the observed decline at this quality.

At q90, baseline PLIP averages 93.1\% ASR with 4:4:4 and 59.0\% with 4:2:0. Its crossing moves from q80 to q30, where accuracy falls 2.7\,pp. QuiltNet and CLIP stay at q20 and q60. No adaptive Kather pair has a median crossing on the 4:4:4 grid. Adaptive mean ASRs differ by less than 9\,pp between encodings at each quality.

\noindent\textit{File size.} For each run and 4:2:0 quality, we use the mean size of triggered files as a byte limit. We choose the highest integer 4:4:4 quality from 1 to 100 whose mean fits that limit. Individual files can be larger.

For all three Kather baselines, the q100 limit selects q95, uses 87\% to 88\% of the budget and keeps mean ASR within 0.1\,pp of the uncompressed rate. PLIP crosses at the median q50 budget (actual q35 in each run), losing 1.9\,pp of accuracy. QuiltNet and CLIP cross at the q30 and q70 budgets. Adaptive QuiltNet now crosses at the q10 budget but loses 25.3\,pp. We omit PanNuke and DigestPath from this comparison.

\subsection{Chest Radiographs}

At q100 with 4:2:0, baseline mean ASR falls by less than 5\,pp for five of six radiograph pairs. CLIP on RSNA18 loses 8.5\,pp. Switching to 4:4:4 moves its crossing from q85 to q10. With the size limit it crosses at the q20 budget (actual q13 or q14). Baseline MedCLIP stays at q80 on COVID and q85 on RSNA18 at equal quality. Both cross at the q85 budget under the size limit.

We also convert the images to grayscale using BT.601 luma without JPEG. For BiomedCLIP, baseline mean ASR falls from 94.1\% to 39.2\% on COVID and from 99.8\% to 39.1\% on RSNA18. Adaptive rates fall from 96.2\% to 54.8\% and from 99.9\% to 48.8\%. The lowest mean ASR for MedCLIP or CLIP after conversion is 84.9\%. Clean accuracy and the control stay unchanged in all 36 radiograph runs.

The pathology tiles already measure $224\times224$. We also compress radiographs at stored resolution ($299\times299$ on COVID and $1024\times1024$ on RSNA18). We upsample the difference between triggered and clean inputs, add it to the stored image and apply JPEG before resizing. Both the trigger and the order of operations change.

Four baseline radiograph pairs cross at model input. Applying JPEG before resizing shifts two crossings to lower qualities and removes one (Table~\ref{tab:stage}).

\begin{table}[!t]
\centering
\caption{Baseline pairs whose $q^*$ changes when JPEG precedes resizing. A dash means fewer than two seeds cross.}
\label{tab:stage}
\small
\begin{tabular*}{\linewidth}{@{\extracolsep{\fill}}llrr@{}}
\toprule
Dataset & Model & Model input & Stored image \\
\midrule
COVID & BiomedCLIP & 20 & 10 \\
RSNA18 & MedCLIP & 85 & 10 \\
RSNA18 & CLIP & 85 & -- \\
\bottomrule
\end{tabular*}
\end{table}

\subsection{Triggers and Other Transformations}

On Kather we test baseline PLIP with \methodname{}, text alone, three replacement patches and six additive patches (Fig.~\ref{fig:triggers}). The additive patches combine side lengths of 32 or 64 pixels with bounds of $8/255$, $16/255$ or $32/255$ per channel. Nine designs cross at q70 or higher. Eight pass, including \methodname{}. Only four reach $q_N$, all additive patches.

After bicubic resizing to half width and height and back without JPEG, adaptive mean ASR exceeds baseline ASR on 14 of 15 pairs. Adaptive MedCLIP averages 45.3\% on COVID and 18.6\% on RSNA18. One COVID seed still reaches 71.1\%.

For JPEG~2000~\cite{jpeg2} we test OpenJPEG ratios of 4, 8, 16, 32, 64 and 128. We take the lowest ratio with ASR below 50\% per seed, rank missing crossings last and apply the accuracy budget at the median. Eight baseline and three adaptive pairs pass. We did not match the codecs by bitrate, and training anticipates only JPEG. These counts cannot rank the codecs.

\section{Limits of Inference}\label{sec:limits}

\noindent\textit{Three seeds.} Five of 30 conditions have observed crossings at least three quality steps apart. The count rises to 16 if missing crossings rank one step beyond q10. On PanNuke and DigestPath the sole flagged image in seed 3 already has the target label. That seed has the lowest uncompressed ASR in all 12 conditions on these datasets. Five of these 12 runs start below 50\%.

\noindent\textit{Shared images.} Splitting by tile can separate patches from one slide~\cite{tiles,leakage}. No DigestPath test tile exactly matches a training tile, yet 18,810 of 18,814 share a source image with the training pool. Depending on the seed, 4,327 to 4,882 share one with a tile used for tuning. The split cannot establish performance on unseen slides.

The training pools contain exact matches for 30 COVID test images and 1,110 of 1,775 RSNA18 test images labeled suspicious for pneumonia. Of 96 RSNA18 tuning images, 10, 4 and 5 match test images for seeds 1, 2 and 3. Pixel checks cannot establish patient separation.

Removing the 1,110 RSNA18 matches leaves 4,800 images. Class proportions change, but none of the six median crossings change. Baseline CLIP now fails ($-10.8$\,pp) and adaptive MedCLIP passes ($+1.2$\,pp) despite losing 12.1\,pp of balanced accuracy. Across all datasets this gives five baseline and one adaptive pass.

\noindent\textit{Clinical interpretation.} Predicting benign for all DigestPath tiles yields 89.2\% accuracy (16,781 of 18,814), above baseline QuiltNet (88.9\%) and CLIP (80.6\%) without JPEG, yet misses every malignant tile. Class averages can also mask subgroup errors~\cite{hidden}. A pass does not establish clinical safety.

\noindent\textit{Selection and transfer.} Selecting and evaluating quality on the same images risks selection bias~\cite{bias}. Other work shows that performance on chest radiographs can vary across hospitals~\cite{shift}. We test one adaptive procedure and do not measure transfer across sites.

\section{Related Work}

\noindent\textit{Backdoors in prompts.} Targeted poisoning links a trigger to a chosen label~\cite{gu2019badnets}. Backdoors can enter during contrastive training~\cite{carlini2022poisoning} or prompt tuning~\cite{hanif2024baple}. Liang et al.~\cite{clipbd} study a contrastive attack called BadCLIP. A second method named BadCLIP, by Bai et al.~\cite{bai2024badclip}, learns image-dependent context. We study the shared prompt in \methodname{}~\cite{hanif2024baple}, where both encoders stay fixed.

\noindent\textit{Compression and attacks.} JPEG can weaken small adversarial perturbations~\cite{dziugaite2016jpg,guo2018countering}. Feature Distillation modifies JPEG quantization to suppress adversarial perturbations~\cite{jpegdefense}. In a separate image classification experiment, moving a fixed trigger reduced attack success~\cite{rethink}. Attacks can anticipate transformations~\cite{shin2017jpeg,athalye2018eot} or survive compression~\cite{xue2023compression}. Duan et al.~\cite{duan2024conditional} optimize JPEG quantization tables to activate a backdoor. Here a separate trigger is already present when a standard JPEG encoder processes the image.

\section{Conclusion and Implications}

Six baseline pairs and no adaptive pairs meet the primary rule. Two passes still leave mean attack success above 50\%. To test transfer, select a quality on separate data and fix the codec, color sampling and pipeline position. Report target rates with and without the trigger on new images.

Metrics should reflect the task~\cite{metrics}. Report recall for each class alongside the mean. For adaptive BiomedCLIP on COVID, balanced accuracy meets the budget despite a 20.01\,pp drop in normal recall.

\noindent\textit{Data use.} Kather, Halama and Marx license the \href{https://zenodo.org/records/1214456}{Kather tiles}~\cite{kather2019} under \href{https://creativecommons.org/licenses/by/4.0/}{CC BY 4.0}. \href{https://warwick.ac.uk/fac/cross_fac/tia/data/pannuke/}{PanNuke}~\cite{gamper2019pannuke,gamper2020pannuke} specifies CC BY-NC-SA 4.0 for its nuclei data. The \href{https://drive.google.com/file/d/1QGz6gCCNaEaadyUSYVs9FiKuliAZi-Th/view}{DigestPath agreement}~\cite{da2022digestpath} bars commercial use and sharing the data or download link.

The \href{https://www.kaggle.com/datasets/tawsifurrahman/covid19-radiography-database}{COVID-19 Radiography Database}~\cite{chowdhury2020covid,rahman2021covid} specifies academic, noncommercial use. Its metadata credit \href{https://bimcv.cipf.es/bimcv-projects/bimcv-covid19/bimcv-covid19-dataset-research-use-agreement-2/}{BIMCV}~\cite{bimcv2020}, COVID-CXNet~\cite{hagh2022cxnet,haghcxr}, \href{https://www.eurorad.org/author-guidelines}{Eurorad}, Hannover Medical School~\cite{winther2020}, Cohen et al.~\cite{cohencxr} and the \href{https://sirm.org/covid-19/}{Italian Society of Medical and Interventional Radiology} for COVID-19 cases. Of 5,096 normal test images, 4,441 come from the same challenge as RSNA18~\cite{chest,shih2019rsna} and 655 from Kermany et al.~\cite{kermanychest}. The \href{https://www.rsna.org/-/media/files/rsna/education/ai-resources-and-training/ai-image-challenge/pneumonia-detection-challenge-terms-of-use-and-attribution.pdf}{RSNA terms} prohibit attempts to identify or contact subjects.

We report only aggregate results for DigestPath and COVID.

\section*{Acknowledgment}
The author used OpenAI Codex to edit the text, check references and results, prepare plots and assist with \LaTeX{} formatting.

\clearpage
\IEEEtriggeratref{26}
\bibliographystyle{IEEEtran}
\bibliography{ojsp-references}
\end{document}